\documentclass[10pt,twocolumn,letterpaper]{article}
\usepackage{times}
\usepackage[table,dvipsnames]{xcolor}
\usepackage{graphicx,amsmath,amssymb,booktabs,tabularx}
\usepackage[T1]{fontenc}
\usepackage[format=plain,labelformat=simple,labelsep=period,font=small]{caption}
\usepackage{enumitem}
\setlist[itemize]{noitemsep,leftmargin=*,topsep=0pt}
\usepackage[expansion=false]{microtype}

\usepackage[numbers,sort&compress]{natbib}
\usepackage[hyphens]{url}
\definecolor{linkblue}{rgb}{0.21,0.49,0.74}
\usepackage[pdfversion=1.7,pagebackref,hypertexnames=false,breaklinks,colorlinks,
            allcolors=linkblue]{hyperref}

\definecolor{bestblue}{RGB}{224,239,249}
\definecolor{gapamber}{RGB}{255,238,213}
\newcommand{\best}[1]{\cellcolor{bestblue}\textbf{#1}}
\newcommand{\gap}[1]{\cellcolor{gapamber}#1}
\newcommand{\tprone}{TPR@1\% FPR}

\makeatletter
\renewcommand{\@maketitle}{%
  \newpage\null\vskip \dimexpr .375in-14pt\relax
  \begin{center}
    {\Large\bfseries \@title\par}
    \nointerlineskip
    \vbox to 73.0273pt{%
      \vskip 6pt
      {\large \@author\par}
      \vskip 2.5pt
      {\normalsize \institutions\par}
      \vskip 2pt
      {\normalsize \benchmarkhomepage\par}
      \vfil
    }%
  \end{center}
}
\renewenvironment{abstract}
  {\centerline{\large\bfseries Abstract}\vspace*{12pt}\noindent\itshape\ignorespaces}
  {\vspace*{12pt}}

\renewcommand{\@seccntformat}[1]{\csname the#1\endcsname}
\newcommand{\sectionheading}{\@startsection{section}{1}{\z@}
  {-10pt plus -2pt minus -2pt}{7pt}{\large\bfseries}}
\font\subheadingfont=ptmb scaled 1100
\newcommand{\subsectionheading}{\@startsection{subsection}{2}{\z@}
  {-8pt plus -2pt minus -2pt}{5pt}{\subheadingfont}}
\renewcommand{\section}{\@ifstar{\sectionheading*}{\numberedheading\sectionheading}}
\renewcommand{\subsection}{\@ifstar{\subsectionheading*}{\numberedheading\subsectionheading}}
\newcommand{\numberedheading}[2]{#1{\texorpdfstring{.~}{}#2}}
\makeatother

\newcommand{\maketitlesupplementary}{%
  \twocolumn[%
    \centering\Large
    \textbf{\papertitle}\\
    \vspace{0.5em}Supplementary Material\\
    \vspace{1em}
  ]%
}

\newcommand{\papertitle}{XBench: Benchmarking Cross-Paradigm Generalization
in AI-Generated Image Detection}
\title{\papertitle}
\author{%
  Yu Pan\textsuperscript{1,\textdagger}\quad
  Jia Wu\textsuperscript{2,\textdagger}\quad
  Liwei Yao\textsuperscript{2}\quad
  Senyuan Shi\textsuperscript{1}\quad
  Zeheng Wang\textsuperscript{3}\\
  Jiayu Zhang\textsuperscript{1}\quad
  Ghada Khoriba\textsuperscript{4}\quad
  Jun Wang\textsuperscript{1,*}\quad
  Ajay Kumar\textsuperscript{5}\quad
  Zitong Yu\textsuperscript{1,*}%
}
\newcommand{\institutions}{%
  \textsuperscript{1}\,Great Bay University\quad
  \textsuperscript{2}\,Shanghai Polytechnic University\quad
  \textsuperscript{3}\,Northeast Normal University\\
  \textsuperscript{4}\,Badya University\quad
  \textsuperscript{5}\,Hong Kong Polytechnic University\quad
  \textsuperscript{\textdagger}\,Equal Contribution\quad
  \textsuperscript{*}\,Corresponding authors%
}
\newcommand{\benchmarkhomepage}{\url{https://huggingface.co/spaces/paoche11/XBench}}
\date{}
\hypersetup{
  pdftitle={\papertitle},
  pdfauthor={Yu Pan, Jia Wu, Liwei Yao, Senyuan Shi, Zeheng Wang,
    Jiayu Zhang, Ghada Khoriba, Jun Wang, Ajay Kumar, Zitong Yu}
}

\begin{document}
\maketitle

\begin{abstract}
AI-generated image detection has made substantial progress, yet existing evaluations focus largely on established generation paradigms and commercial-generator samples. Promising alternatives, including autoregressive, recursive, MeanFlow, and drifting models, remain less explored, leaving detector preferences across generation mechanisms and sources insufficiently understood. We introduce XBench, a collection of 12,000 generated images from twelve configurations and ten model families, organized into nine generation-mechanism groups. We evaluate fifteen fixed detector configurations on XBench and six external collections or subsets, using shared real-image controls and independently calibrated low-false-positive thresholds. The results reveal detector-specific preferences and coverage gaps. DDA achieves 98.53\% mean reference AUC but 87.83\% on Drifting; its recall is 95.31\% on the GenAI-Bench commercial subset and 73.54\% on XBench at a nominal 1\% false-positive rate. DGS-Net retains 99.20\% mean XBench AUC yet recalls only 48.90\% of pMF images at this operating point. FatFormer reaches 99.23\% mean XBench AUC and the highest mean calibrated recall, 93.22\%, while recalling 1.31\% of the GenAI-Bench subset. FakeVLM achieves the highest mean XBench AUC, 99.34\%, with 88.07\% recall. By distinguishing weak baseline capability from transfer losses and low-FPR blind spots, XBench assesses detection beyond mainstream generation settings.
\end{abstract}

\section{Introduction}
\label{sec:intro}

Image generation is advancing through increasingly diverse generative processes. Alongside GANs and diffusion models, discrete and continuous autoregression, recursive generation, MeanFlow, and drifting models offer promising synthesis approaches~\cite{sun_2024_llamagen,tschannen_2023_givt,li_2025_fractal,geng_2025_meanflow,deng_2026_drifting}. Their differences extend beyond model scale: they change how images are represented, how predictions depend on one another, and whether inference follows an iterative trajectory or a direct mapping. A detector that succeeds on familiar outputs may lose coverage when these processes change.
\begin{figure}
    \centering
    \includegraphics[width=\linewidth]{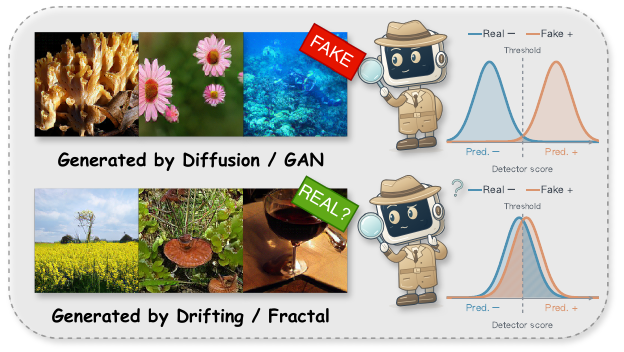}
    \caption{\textbf{Motivation for cross-paradigm evaluation:} Detection
cues effective on familiar GAN and diffusion outputs may transfer
unevenly to emerging generation systems.}
    \label{fig:1}
\end{figure}
Existing benchmarks have established the value of cross-generator evaluation~\cite{zhu_2023_genimage,ojha_2023_universal,park_2024_community}. However, widely used evidence still largely comes from GAN and diffusion outputs, while detection across several emerging mechanisms remains less explored (Figure~\ref{fig:1}). Recent autoregressive detection benchmarks~\cite{zhang_2025_d3qe} address part of this gap but do not resolve coverage across the broader range of drifting, recursive, continuous-token, and one-step systems. As these generators become more capable, their detection coverage becomes a practical question.
\begin{figure*}[t]
    \centering
    \includegraphics[width=\linewidth]{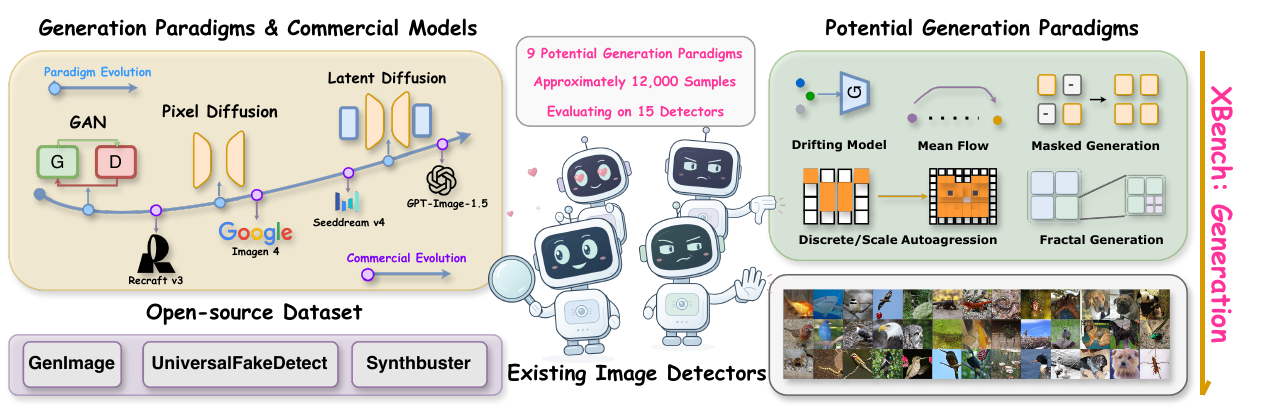}
    \caption{\textbf{Overview of XBench:} Twelve generator configurations from ten model families provide 12,000 images across nine paradigms. Evaluation of fifteen detector configurations examines preferences across these mechanisms, established public collections and commercial-generator samples.}
    \label{fig:2}
\end{figure*}
Evaluation sources introduce a complementary concern. Public datasets and commercial-generator collections differ in their generator mix, image content, processing, and release history. High performance on one source can therefore favor the cues that source exposes. A commercial model may be easy for one detector and difficult for another, even when both detectors perform strongly on established benchmarks. Measuring these preferences requires placing generation mechanisms and source collections in the same evaluation, rather than relying on an aggregate ranking.

We introduce \textbf{XBench} (Figure~\ref{fig:2}), a benchmark addressing two questions: \emph{Do detectors favor particular generation paradigms? Do they favor established public datasets or commercial-generator samples?} XBench contains 12,000 generated images from twelve configurations and ten model families, organized into nine mechanism groups. The generation protocol aligns ImageNet class coverage across configurations and retains generator-level results. We evaluate fifteen fixed detector configurations, including three MLLM systems, on XBench and six external collections or selected subsets. Shared real images and independent threshold calibration connect native decisions, ranking quality, and low-FPR recall across sources. This design distinguishes preferences that persist across collections from coverage gaps concentrated in individual generator configurations.

The results reveal uneven detection coverage across mechanisms and sources. DDA has 98.53\% mean AUC on the three reference collections but 87.83\% on Drifting. DGS-Net retains 99.20\% mean AUC, yet recalls only 48.90\% of pMF images at a nominal 1\% FPR operating point. Source preferences also differ: DDA recalls 95.31\% of the GenAI-Bench commercial subset, while DGS-Net recalls 0.00\% under the same calibration protocol. FatFormer achieves 99.23\% mean XBench AUC and the highest mean calibrated recall, 93.22\%, while its recall on GenAI-Bench is 1.31\%. FakeVLM achieves the highest mean XBench AUC, 99.34\%, with 88.07\% recall. These strengths show why aggregate rankings must be assessed alongside generator-specific and source-specific coverage. Our contributions are threefold:
\begin{itemize}
\item \textbf{Generation coverage beyond mainstream settings.} We construct a traceable, class-aligned collection spanning nine generation-mechanism groups, twelve configurations, and ten model families.
\item \textbf{Joint evaluation of mechanism and source preferences.} We compare fifteen detector configurations across XBench and six reference collections or commercial subsets, combining AUC, class-specific accuracy, and independently calibrated low-FPR recall.
\item \textbf{An evidence-based account of detection gaps.} We distinguish weak baseline discrimination from transfer loss and expose generator-specific missed detections and low-FPR blind spots.
\end{itemize}
\section{Related Work}
\label{sec:related_work}

\subsection{Benchmarks for AI-Generated Image Detection}
\label{sec:detection_benchmarks}

Existing benchmarks expand image-detection evaluation along several dimensions. GenImage~\cite{zhu_2023_genimage} provides a million-scale GAN and diffusion collection for cross-generator transfer and degradation robustness. Community Forensics~\cite{park_2024_community} covers thousands of latent diffusion models and dozens of other open-source and commercial generators, demonstrating the value of diverse training sources.

Other resources target deployment conditions or specific generator families. RRDataset~\cite{li_2025_rrdataset} evaluates scenario transfer, repeated social-media transmission, and re-digitization. ARForensics, introduced with D3QE~\cite{zhang_2025_d3qe}, covers seven visual autoregressive models. DDA's EvalGEN~\cite{chen_2025_dda} also evaluates recent architectures, including visual autoregression. Thus, both source diversity and emerging-generator detection are established benchmark directions.

XBench complements these resources by jointly examining mechanism and source preferences. Its 12,000 images span twelve configurations in nine mechanism groups, bringing drifting, MeanFlow, fractal recursion, several autoregressive factorizations, global refinement, and parallel masked generation into a shared class-conditional evaluation. In Appendix, we present the detailed sample composition parts of XBench and those from other sources. The contribution is this combined evaluation scope and analysis, extending generator diversity with explicit mechanism grouping and operating-point comparisons.

\subsection{Image detection methods.}
Early work studies transferable CNN synthesis artifacts~\cite{wang_2020_cnndetection}. Frequency and residual methods expose forgery traces through phase, frequency decomposition, or high-frequency features~\cite{liu_2021_spsl,qian_2020_f3net,luo_2021_srm}, while UCF~\cite{yan_2023_ucf} seeks common forgery features. DIRE~\cite{wang_2023_dire} uses diffusion reconstruction errors. CLIP-based approaches exploit pretrained representations and adaptation~\cite{ojha_2023_universal,liu_2024_fatformer,yan_2024_effort,chen_2025_dda,yan_2025_dgsnet}. More recently, TranX-Adapter~\cite{xadapter}, FakeVLM~\cite{wen_2025_fakevlm}, and FakeReasoning~\cite{gao_2025_fakereasoning} integrate visual evidence with multimodal language modeling. Our evaluation spans these approaches and tests whether their observed strengths cover less familiar generation processes.

\subsection{Image Generation Paradigms}
\label{sec:generative_paradigms}

We summarize the objectives and factorizations underlying these design choices. Let $x\sim p_{\mathrm{data}}$ be an image, $z\sim p_z$ a prior sample, and $\theta$ the generator parameters; conditioning is omitted.

\paragraph{Adversarial generation.}
GANs~\cite{goodfellow_2014_gan} train $G_\theta$ against a discriminator $D_\phi$. The original minimax objective is
\begin{equation}
\begin{aligned}
\min_{\theta}\max_{\phi}\;&
\mathbb{E}_{x\sim p_{\mathrm{data}}}[\log D_\phi(x)] \\
&+\mathbb{E}_{z\sim p_z}[\log(1-D_\phi(G_\theta(z)))].
\end{aligned}
\label{eq:rw_gan}
\end{equation}
Inference maps noise directly to an image. Representative developments include convolutional architectures in DCGAN~\cite{radford_2015_dcgan}, large-scale class-conditional synthesis in BigGAN~\cite{brock_2018_biggan}, and architectural and training refinements in StyleGAN2~\cite{karras_2019_stylegan2}.

\paragraph{Diffusion generation.}
DDPM~\cite{ho_2020_ddpm} reverses noise corruption using
\begin{equation}
\begin{aligned}
x_t &= \sqrt{\bar\alpha_t}\,x+\sqrt{1-\bar\alpha_t}\,\epsilon, \\
\mathcal{L}_{\mathrm{diff}}
&=\mathbb{E}_{x,\epsilon,t}
\big[\|\epsilon-\epsilon_\theta(x_t,t)\|_2^2\big],
\end{aligned}
\label{eq:rw_diffusion}
\end{equation}
where $\epsilon\sim\mathcal{N}(0,I)$ and $\bar\alpha_t$ is the cumulative signal coefficient. DDIM~\cite{song_2020_ddim} accelerates sampling through a non-Markovian formulation with the same training objective, while score-based SDEs~\cite{song_2020_scoresde} connect diffusion to continuous-time stochastic dynamics. Latent diffusion~\cite{rombach_2022_ldm} reduces computational requirements by performing generation in an autoencoder's latent space.

\paragraph{Flow matching.}
Flow Matching~\cite{lipman_2022_flowmatching} learns a velocity field. A linear conditional path in data-to-noise time gives
\begin{equation}
\begin{aligned}
x_t &=(1-t)x+tz, \\
\mathcal{L}_{\mathrm{FM}}
&=\mathbb{E}_{x,z,t}
\big[\|v_\theta(x_t,t)-(z-x)\|_2^2\big],
\end{aligned}
\label{eq:rw_flowmatching}
\end{equation}
with independent $x,z$ and $t\sim\mathcal{U}[0,1]$. Sampling integrates $\mathrm{d}x_t/\mathrm{d}t=v_\theta(x_t,t)$ from $t=1$ to $0$; other probability paths are also supported. Related formulations include Rectified Flow~\cite{liu_2022_rectifiedflow}, which learns transport along straight interpolation paths, and stochastic interpolants~\cite{albergo_2022_interpolants}, which construct continuous flows through interpolating probability densities.

\paragraph{Autoregressive generation.}
Next-token methods, including Taming Transformers~\cite{esser_2020_taming} and LlamaGen~\cite{sun_2024_llamagen}, predict tokens $s_i$, whereas VAR~\cite{tian_2024_var} predicts successive scale maps $r_k$:
\begin{equation}
\begin{aligned}
p_\theta(s)&=\prod_{i=1}^{N}p_\theta(s_i\mid s_{<i}), \\
p_\theta(R)&=\prod_{k=1}^{K}p_\theta(r_k\mid r_{<k}).
\end{aligned}
\label{eq:rw_autoregressive}
\end{equation}
Beyond discrete tokens, GIVT~\cite{tschannen_2023_givt} models continuous-valued tokens using Gaussian mixture outputs, while MAR~\cite{li_2024_mar} uses a diffusion head to model conditional token distributions under masked autoregressive generation. These methods vary both the token representation and the unit of conditional prediction.

\paragraph{Fractal generation.}
Fractal Generative Models~\cite{li_2025_fractal} recursively compose generative modules. An autoregressive block decomposition is
\begin{equation}
p_\theta(B\mid c)
=\prod_{j=1}^{k}p_\theta(B_j\mid B_{<j},c),
\label{eq:rw_fractal}
\end{equation}
where $B_j$ are child blocks and $c$ is context. Recursion proceeds down to pixels, overlapping with autoregressive factorization. Building on this framework, FGM-HD~\cite{zhang_2025_fgmhd} explores generation diversity through Hausdorff-dimension-based training and rejection sampling.

\paragraph{MeanFlow and one-step generation.}
For $\mathrm{d}\xi_t/\mathrm{d}t=v(\xi_t,t)$, MeanFlow~\cite{geng_2025_meanflow} models average velocity:
\begin{equation}
\begin{aligned}
u(\xi_t,r,t)&=\frac{1}{t-r}\int_r^t v(\xi_\tau,\tau)\,\mathrm{d}\tau, \\
\hat{x}&=z-u_\theta(z,0,1).
\end{aligned}
\label{eq:rw_meanflow}
\end{equation}
The interval is $0\leq r<t\leq1$. The learned $u_\theta$ supports one-step sampling. Improved Mean Flows~\cite{geng_2025_imf} refine the training objective and guidance mechanism, while Pixel Mean Flows~\cite{lu_2026_pmf} extend this approach to generation directly in pixel space. Consistency Models~\cite{song_2023_consistency} offer another direct noise-to-data approach.

\paragraph{Drifting models.}
Drifting Models~\cite{deng_2026_drifting} evolve the generated distribution during training. For $x_\theta=f_\theta(z)$ and $q_\theta=(f_\theta)_{\#}p_z$,
\begin{equation}
\begin{aligned}
y_{\mathrm{tgt}}
&=\operatorname{sg}\!\big[x_\theta+\mathbf{V}_{p_{\mathrm{data}},q_\theta}(x_\theta)\big], \\
\mathcal{L}_{\mathrm{drift}}
&=\mathbb{E}_{z}\big[\|x_\theta-y_{\mathrm{tgt}}\|_2^2\big],
\end{aligned}
\label{eq:rw_drifting}
\end{equation}
where $\operatorname{sg}$ stops gradients and the drifting field $\mathbf{V}_{p,q}$ vanishes when $p=q$. The field guides training; inference uses the single mapping $f_\theta(z)$. Subsequent work explores more efficient field evaluation through low-rank kernel approximations in DriftXpress~\cite{falahati_2026_driftxpress}, and richer training targets constructed from sequential drifting terms in Lookahead Drifting Model~\cite{zhang_2026_lookahead}.

\section{Methodology}
\label{sec:methodology}
XBench is designed to assess whether existing AI-generated image detectors transfer across changes in generation mechanisms. We organize publicly available generative systems into mechanism groups and apply a shared class-conditional sampling protocol. This section describes generator coverage, semantic conditions, sampling settings, and the checks required for sample inclusion.

\subsection{Generation Mechanism Coverage}
\label{sec:mechanism_coverage}

The generation protocol covers twelve model/scale configurations from ten model families, organized into nine mechanism groups (Table~\ref{tab:generation_settings}). These groups distinguish the main generation process and output representation: \textbf{(i) drifting};
\textbf{(ii) discrete token autoregression};
\textbf{(iii) next-scale autoregression};
\textbf{(iv) continuous token autoregression};
\textbf{(v) masked autoregression with a diffusion token head};
\textbf{(vi) fractal recursive generation};
\textbf{(vii) MeanFlow-based one-step generation};
\textbf{(viii) global iterative refinement}; and
\textbf{(ix) parallel masked token generation}. They are operational groups for evaluation, with overlapping architectural and probabilistic choices, rather than mutually exclusive theoretical categories.

LlamaGen-L~\cite{sun_2024_llamagen}, VAR-d16~\cite{tian_2024_var}, and GIVT-Causal~\cite{tschannen_2023_givt} cover discrete next-token, next-scale, and continuous next-token prediction, respectively. MAR-B~\cite{li_2024_mar} combines masked autoregression with a diffusion-based token head and is therefore reported as a hybrid group. FractalMAR~\cite{li_2025_fractal} contributes Base, Large, and Huge configurations using recursive masked generation with categorical RGB prediction at the terminal level. These configurations share one mechanism group.
The remaining groups comprise pixel-space Drifting~\cite{deng_2026_drifting}, MeanFlow-based pMF-B/16~\cite{lu_2026_pmf} and iMF-B/2~\cite{geng_2025_imf}, GRN-C2I-B~\cite{han_2026_grn}, and MaskGIT-ImageNet256~\cite{chang_2022_maskgit}. We retain the pixel/latent distinction within MeanFlow. Conventional GAN and diffusion outputs enter through the external reference collections in Section~\ref{sec:experiments}. Grouping follows the primary generation process: several tokenizers use adversarial or perceptual training, iMF uses a Stable Diffusion VAE, and MAR uses a diffusion head.

\begin{table*}[t]
\centering
\caption{\textbf{Generation configurations in XBench:} All configurations use ImageNet class conditions and target native $256\times256$ RGB output. FractalMAR contributes three size variants with different numbers of parameters (Base, Large, Huge), while pMF and iMF share one mechanism group.}
\label{tab:generation_settings}
\footnotesize
\setlength{\tabcolsep}{3pt}
\renewcommand{\arraystretch}{1.15}
\begin{tabular}{@{}p{0.05\textwidth}p{0.17\textwidth}p{0.18\textwidth}p{0.25\textwidth}p{0.27\textwidth}@{}}
\toprule
Group & Configuration & Representation & Sampling schedule & Guidance and sampling controls \\
\midrule
G1 & Drifting pixel-B & Direct pixels & One forward evaluation & Guidance-conditioning value $1.0$; noise temperature $1.0$ \\
G2 & LlamaGen-L & Discrete VQ tokens & 256 sequential token predictions & CFG $1.75$; $T=1.0$; no top-$k$/top-$p$ truncation \\
G3 & VAR-d16 & Multiscale VQ tokens & 10 scales; 680 tokens in total & Scale-dependent cfg $1.5$; top-$k=900$, top-$p=0.96$ \\
G4 & GIVT-Causal & Continuous VAE tokens & 256 sequential token predictions & Density-based CFG $0.4$; temperature $0.95$ \\
G5 & MAR-B & Continuous VAE tokens & 64 masked rounds; 100 diffusion steps per round & Linear CFG up to $2.9$; noise temperature $1.0$ \\
G6 & FractalMAR-B/L/H & Recursive pixel blocks & Nested masked rounds $[64,16,16]$ & CFG $29/21/19$; logits multiplier $1.1$ \\
G7 & pMF-B/16 & Direct pixels & One mean-velocity update & $\omega=7.5$; conditioning interval $[0.1,0.8]$ \\
G7 & iMF-B/2 & Continuous VAE latents & One mean-velocity update, then VAE decoding & $\omega=8.0$; conditioning interval $[0.4,0.65]$ \\
G8 & GRN-C2I-B & HBQ categorical latents & 50 global refinement steps & CFG $2.35$ for $0.44<t<1$; $\tau=1.31$ \\
G9 & MaskGIT-IN256 & Discrete VQ tokens & 16 parallel masked iterations & No additional CFG; choice temperature $4.5$ \\
\bottomrule
\end{tabular}
\end{table*}
\subsection{Shared Class-Conditional Sampling}
\label{sec:conditional_sampling}

We use the 1,000 ImageNet classes~\cite{russakovsky_2014_imagenet} to align semantic coverage across generators. Each configuration receives the same class IDs, checked against the standard WordNet synset ordering. All twelve configurations use their native class-conditioning inputs. Shared conditions specify semantic categories, rather than paired compositions or pixel-level correspondence with real images.

The request plan specifies one image per class and configuration. The completed evaluation contains 1,000 generated images per configuration, totaling 12,000 images. The shared class requests align semantic coverage without assuming identical image compositions.

Request identity and seed derive from the synset and replicate index, fixed to zero here. Sampling uses batch size one and initializes random-number generators per image. Technical retries preserve the request and seed; seeds support traceability across implementations.

\subsection{Model-Specific Generation Settings}
\label{sec:sampling_settings}

We use released pretrained weights and their corresponding tokenizers or decoders, with sampling parameters fixed before generation (Table~\ref{tab:generation_settings}). LlamaGen predicts raster-order tokens; VAR predicts ten successive scales in parallel within each scale. GIVT-Causal uses Gaussian mixture outputs. MAR combines cosine masking with an inner diffusion sampler, while FractalMAR applies nested cosine masking down to categorical RGB prediction. MAR and MaskGIT use converted weight releases, whose provenance is distinguished from direct upstream checkpoints.

Drifting produces pixels in one forward evaluation. pMF and iMF each use one mean-velocity update, with additional VAE decoding for iMF. Their guidance scales and intervals are network-conditioning inputs. GRN uses a fixed budget of 50 global categorical refinement steps, with adaptive-step sampling disabled. MaskGIT starts from fully masked tokens and uses 16 prediction and remasking iterations with a cosine schedule. Its choice temperature controls randomized confidence-based remasking rather than the categorical logits temperature used by LlamaGen.

All configurations produce native $256\times256$ images stored as lossless three-channel, 8-bit RGB PNGs, without additional resizing or image enhancement. Output conversion follows each implementation's clipping and quantization rules. Each generation job uses one NVIDIA H100 80GB GPU in a model-specific environment.
\section{Experiments}
\label{sec:experiments}

We investigate two questions: \textbf{(1) Do detectors favor particular generation paradigms? (2) Do they favor established public datasets or commercial-generator samples?} We evaluate fifteen fixed detector configurations and examine discrimination, native decisions, and recall under a low false-positive budget. The evidence distinguishes broad detection weakness from transfer losses in otherwise capable systems.

\subsection{Evaluation Protocol}
\label{sec:protocol}

\paragraph{Collections.}
Alongside XBench, we evaluate 12,000 generated images from eight GenImage domains~\cite{zhu_2023_genimage}, 12,000 from nineteen UniversalFakeDetect (UFD) domains~\cite{ojha_2023_universal}, and 9,000 official Synthbuster records from nine generators~\cite{bammey_2024_synthbuster}. To examine recent commercial sources, we add a 1,600-image Midjourney v6 subset from GenAI-Bench~\cite{li_2024_genaibench}, 2,000 images from eight commercial sources in the Microsoft--Northwestern--WITNESS benchmark (MNW)~\cite{roca_2026_mnw}, and 6,000 images from six commercial sources in Community Forensics (CF)~\cite{park_2024_community}. The evaluation includes 54,600 generated-image records. A shared set of 5,000 ImageNet real test images provides the real control for every source; a separate set of 5,000 real images calibrates low-FPR thresholds. Appendix~\ref{app:data} details source composition and record accounting.

\begin{table*}[t]
\centering
\caption{\textbf{Detection accuracy across the nine XBench generation mechanisms (\%).} Generation columns report F.Acc and the final column reports R.Acc. FractalMAR and MeanFlow entries average their constituent configurations. Blue denotes the highest displayed value among complete-coverage configurations and amber marks examples analyzed in the text. High F.Acc must be read alongside R.Acc.}
\label{tab:mechanisms}
\footnotesize\setlength{\tabcolsep}{2.3pt}\renewcommand{\arraystretch}{1.12}
\begin{tabular*}{\textwidth}{@{\extracolsep{\fill}}lcccccccccc@{}}
\toprule
& \multicolumn{9}{c}{XBench generation mechanisms: F.Acc} & Real \\
\cmidrule(lr){2-10}
Detector & \shortstack{Drifting\\G1} & \shortstack{Discrete AR\\G2} & \shortstack{Next-scale\\G3} & \shortstack{Continuous AR\\G4} & \shortstack{MAR\\G5} & \shortstack{Fractal\\G6} & \shortstack{MeanFlow\\G7} & \shortstack{Refinement\\G8} & \shortstack{Masked\\G9} & R.Acc \\
\midrule
CLIP LoRA + LP & \best{100.00} & 67.70 & 92.00 & 54.30 & 55.00 & 66.73 & \gap{15.10} & 33.40 & 48.80 & 61.92 \\
CLIP multi-task & \best{100.00} & 90.80 & 98.30 & 80.20 & 81.60 & 88.63 & 61.85 & 84.10 & 77.50 & 28.86 \\
FatFormer & 97.30 & 71.70 & 86.00 & 96.00 & 85.30 & 92.37 & 94.65 & 84.00 & 99.40 & \best{99.36} \\
Xception & 15.10 & 18.70 & 15.20 & 14.60 & 15.90 & 12.60 & 17.70 & 33.20 & 20.30 & 86.70 \\
SPSL & 56.00 & 61.40 & 61.30 & 55.80 & 60.30 & 64.57 & 58.60 & 75.60 & 60.70 & 43.82 \\
F3Net (FAD) & 62.00 & 73.40 & 72.30 & 66.40 & 66.80 & 73.33 & 68.75 & 85.10 & 68.30 & 29.64 \\
SRM & 99.10 & 98.70 & 99.30 & 99.20 & \best{99.70} & 99.60 & 99.45 & 99.60 & 99.40 & \gap{0.98} \\
UCF & 56.50 & 65.60 & 65.00 & 61.30 & 67.40 & 60.43 & 62.15 & 80.60 & 64.40 & 36.16 \\
DDA & \gap{26.10} & 77.60 & 81.20 & 77.20 & 94.50 & 71.53 & 82.00 & 99.10 & 64.40 & 98.62 \\
DIRE & 99.90 & \best{99.70} & 99.60 & \best{99.70} & 99.10 & \best{99.83} & \best{99.60} & 99.30 & 99.70 & \gap{1.12} \\
Effort & 89.80 & 95.30 & 92.90 & 88.50 & 90.70 & 84.93 & 92.55 & 97.10 & 93.40 & 72.60 \\
DGS-Net & 93.70 & \best{99.70} & \best{100.00} & \best{99.70} & 98.60 & 98.73 & 92.85 & \best{100.00} & \best{100.00} & 91.64 \\
TranX-Adapter 2B & 66.60 & 85.10 & 69.50 & 71.90 & 81.90 & 62.57 & 96.65 & 96.90 & 78.70 & 88.72 \\
FakeVLM 7B & \gap{65.70} & 98.30 & 95.40 & 95.60 & 86.20 & \gap{70.87} & 86.45 & 94.70 & 99.50 & 99.28 \\
FakeReasoning 13B$^{\dagger}$ & 95.00 & 90.10 & 95.00 & 93.20 & 97.50 & 93.93 & 94.55 & 98.10 & 93.70 & 63.02 \\
\bottomrule
\end{tabular*}
\end{table*}

\begin{table*}[t]
\centering
\caption{\textbf{Performance across reference collections, commercial subsets, and XBench (\%).} Each collection reports F.Acc and AUC; the last column reports shared R.Acc. GenAI-Bench, MNW, and CF contain only the selected commercial subsets described in Appendix~\ref{app:data}.}
\label{tab:sources}
\scriptsize\setlength{\tabcolsep}{1.55pt}\renewcommand{\arraystretch}{1.13}
\begin{tabular*}{\textwidth}{@{\extracolsep{\fill}}l*{15}{r}@{}}
\toprule
& \multicolumn{6}{c}{Original reference collections} & \multicolumn{6}{c}{Additional commercial-generator subsets} & \multicolumn{2}{c}{XBench} & Shared \\
\cmidrule(lr){2-7}\cmidrule(lr){8-13}\cmidrule(lr){14-15}
& \multicolumn{2}{c}{GenImage} & \multicolumn{2}{c}{UFD} & \multicolumn{2}{c}{Synthbuster} & \multicolumn{2}{c}{GenAI-Bench} & \multicolumn{2}{c}{MNW} & \multicolumn{2}{c}{CF} & \multicolumn{2}{c}{12 configs.} & Real \\
\cmidrule(lr){2-3}\cmidrule(lr){4-5}\cmidrule(lr){6-7}\cmidrule(lr){8-9}\cmidrule(lr){10-11}\cmidrule(lr){12-13}\cmidrule(lr){14-15}
Detector & F.Acc & AUC & F.Acc & AUC & F.Acc & AUC & F.Acc & AUC & F.Acc & AUC & F.Acc & AUC & F.Acc & AUC & R.Acc \\
\midrule
CLIP LoRA + LP & 46.60 & 55.61 & 31.58 & 44.86 & 27.83 & 36.60 & 0.50 & 9.71 & 0.45 & 10.88 & 34.55 & 48.39 & 56.80 & 63.71 & 61.92 \\
CLIP multi-task & 58.72 & 42.56 & 60.18 & 45.88 & 41.46 & 30.00 & 1.75 & 7.28 & 5.50 & 10.22 & 44.72 & 31.34 & 83.51 & 64.20 & 28.86 \\
FatFormer & 56.04 & 90.73 & 92.53 & 99.07 & 40.77 & 84.36 & 0.81 & 42.06 & 9.45 & 73.06 & 11.55 & 76.92 & 90.51 & 99.23 & \best{99.36} \\
Xception & 35.08 & 56.95 & 31.72 & 54.09 & 12.73 & 46.17 & 13.44 & 44.51 & 21.65 & 51.60 & 24.13 & 50.10 & 17.18 & 51.00 & 86.70 \\
SPSL & 66.59 & 58.40 & 68.06 & 59.69 & 43.47 & 41.43 & 61.31 & 51.70 & 67.00 & 55.93 & 60.53 & 51.69 & 61.83 & 53.91 & 43.82 \\
F3Net (FAD) & 81.72 & 66.31 & 72.65 & 59.39 & 61.60 & 47.61 & 75.00 & 54.41 & 82.35 & 64.44 & 83.88 & 66.73 & 70.98 & 52.67 & 29.64 \\
SRM & \best{99.39} & 58.43 & 95.89 & 59.65 & \best{99.76} & 47.59 & 99.44 & 47.98 & \best{99.25} & 49.82 & \best{99.50} & 57.57 & 99.39 & 50.17 & 0.98 \\
UCF & 72.32 & 61.38 & 67.42 & 58.17 & 47.33 & 39.81 & 60.19 & 47.80 & 66.65 & 53.69 & 68.15 & 55.33 & 63.87 & 53.15 & 36.16 \\
DDA & 84.34 & 97.78 & 80.83 & 98.31 & 94.57 & 99.50 & 95.75 & \best{99.67} & 82.50 & \best{98.65} & 91.25 & \best{99.34} & \gap{74.89} & 96.85 & 98.62 \\
DIRE & 98.33 & 52.24 & 98.58 & 55.23 & 99.73 & 51.77 & \best{99.50} & 51.28 & 99.00 & 42.70 & 97.48 & 43.25 & \best{99.64} & 56.74 & 1.12 \\
Effort & 88.11 & 89.62 & 90.69 & 87.83 & 88.00 & 90.12 & 30.13 & 60.32 & 63.80 & 76.47 & 77.42 & 84.61 & 90.63 & 90.14 & 72.60 \\
DGS-Net & 96.59 & 99.00 & \best{99.25} & 99.69 & 82.13 & 91.58 & \gap{0.00} & \gap{44.18} & \gap{9.15} & 63.07 & 64.27 & 84.30 & 97.80 & 99.20 & 91.64 \\
TranX-Adapter 2B & 90.46 & 95.40 & 94.47 & 96.99 & 90.61 & 96.19 & \gap{22.25} & 72.23 & 70.75 & 89.55 & 70.43 & 89.35 & 77.63 & 90.09 & 88.72 \\
FakeVLM 7B & 97.99 & \best{99.90} & 95.26 & \best{99.73} & 92.09 & \best{99.73} & \gap{61.81} & 98.46 & 76.25 & 98.63 & 78.50 & 98.77 & 85.08 & \best{99.34} & 99.28 \\
FakeReasoning 13B$^{\dagger}$ & 84.27 & 78.58 & 90.39 & 81.06 & 72.44 & 68.24 & 60.50 & 65.27 & 22.10 & 31.76 & 78.49 & 72.78 & 94.46 & 83.64 & 63.02 \\
\bottomrule
\end{tabular*}
\end{table*}

\begin{table*}[t]
\centering
\caption{\textbf{\tprone\ across evaluation sources (\%).} One threshold per detector is calibrated on independent real images and reused across all sources. The final column gives the actual FPR on the real test set. XBench averages twelve configuration-level TPRs.}
\label{tab:recall}
\footnotesize\setlength{\tabcolsep}{3pt}\renewcommand{\arraystretch}{1.12}
\begin{tabular*}{\textwidth}{@{\extracolsep{\fill}}lcccccccc@{}}
\toprule
& \multicolumn{3}{c}{Original reference collections} & \multicolumn{3}{c}{Commercial subsets} & XBench & Actual \\
\cmidrule(lr){2-4}\cmidrule(lr){5-7}
Detector & GenImage & UFD & Synthbuster & GenAI-Bench & MNW & CF & Mean & FPR \\
\midrule
CLIP LoRA + LP & 15.03 & 18.43 & 9.56 & 0.00 & 0.00 & 2.30 & 22.41 & 1.12 \\
CLIP multi-task & 0.76 & 2.73 & 0.08 & 0.00 & 0.00 & 0.13 & 2.03 & 1.14 \\
FatFormer & 61.91 & 94.28 & 47.49 & 1.31 & 14.40 & 16.47 & \best{93.22} & 1.24 \\
Xception & 7.31 & 10.03 & 1.72 & 1.56 & 2.10 & 2.85 & 1.61 & 0.86 \\
SPSL & 2.24 & 8.14 & 1.03 & 0.63 & 1.05 & 1.02 & 1.92 & 0.84 \\
F3Net (FAD) & 4.13 & 9.08 & 2.47 & 1.19 & 3.90 & 4.43 & 1.53 & 0.94 \\
SRM & 4.49 & 7.88 & 1.70 & 0.69 & 1.00 & 1.60 & 1.85 & 1.06 \\
UCF & 4.37 & 9.78 & 0.92 & 0.75 & 1.65 & 2.68 & 3.03 & 1.06 \\
DDA & 83.37 & 79.55 & 94.10 & \best{95.31} & \best{81.15} & \best{90.32} & \gap{73.54} & 1.24 \\
DIRE & 1.11 & 1.93 & 0.43 & 0.13 & 0.00 & 0.13 & 0.88 & 0.96 \\
Effort & 36.14 & 7.00 & 34.39 & 0.19 & 4.40 & 12.68 & \gap{17.57} & 0.86 \\
DGS-Net & 85.49 & 94.06 & 68.67 & \gap{0.00} & \gap{0.15} & 58.38 & 85.47 & 0.94 \\
TranX-Adapter 2B & 67.31 & 62.00 & 47.29 & \gap{0.94} & 25.55 & 36.70 & 37.80 & 0.88 \\
FakeVLM 7B & \best{98.53} & \best{95.96} & \best{94.43} & 67.69 & 80.90 & 83.27 & 88.07 & 0.84 \\
FakeReasoning 13B$^{\dagger}$ & 7.42 & 11.79 & 4.53 & 3.06 & 1.85 & 3.66 & 5.90 & 1.18 \\
\bottomrule
\end{tabular*}
\end{table*}

\paragraph{Detectors.}
The configurations include two adapted CLIP variants, CLIP LoRA + LP and CLIP multi-task~\cite{radford_2021_clip,hu_2021_lora}; FatFormer~\cite{liu_2024_fatformer}; Xception~\cite{chollet_2017_xception}; SPSL~\cite{liu_2021_spsl}; F3Net (FAD)~\cite{qian_2020_f3net}; SRM~\cite{luo_2021_srm}; UCF~\cite{yan_2023_ucf}; DDA~\cite{chen_2025_dda}; DIRE~\cite{wang_2023_dire}; Effort~\cite{yan_2024_effort}; and DGS-Net~\cite{yan_2025_dgsnet}. We also evaluate three multimodal large language model (MLLM) systems: TranX-Adapter with Qwen3-VL-2B~\cite{xadapter}, FakeVLM 7B~\cite{wen_2025_fakevlm}, and FakeReasoning 13B~\cite{gao_2025_fakereasoning}.

FatFormer uses the published ProGAN-trained RGB checkpoint and matching native preprocessing. The two CLIP variants retain local DIRE-residual-trained weights evaluated directly on RGB. Five FF++ face-forgery checkpoints and DDA's resizing without padding retain their recorded protocols. TranX-Adapter and FakeVLM use fixed candidate-answer likelihood scores; FakeReasoning uses its generated-conclusion margin. Checkpoints, input adapters, and scores remain fixed across sources (Appendix~\ref{app:detectors}). Fourteen configurations have complete coverage, including all 64,600 FatFormer scores; FakeReasoning ($\dagger$) retains 25 scoring failures and uses valid scores.

\begin{figure}[t]
    \centering
    \includegraphics[width=\linewidth]{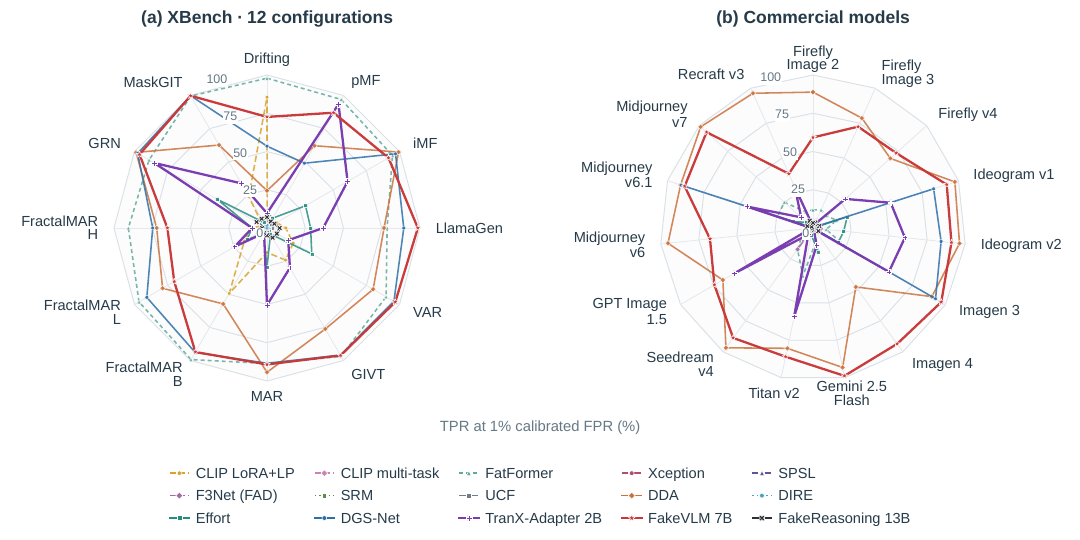}
    \caption{\textbf{Calibrated recall across generation configurations and commercial models.} Panels show twelve XBench configurations and fifteen commercial model versions at a nominal 1\% FPR target. Detector thresholds use independent real calibration images; actual test FPRs vary. FakeReasoning results are conditional on valid scores.}
    \label{fig:4}
\end{figure}

\paragraph{Metrics.}
We report ROC AUC, F.Acc on generated images, R.Acc on real images, and \tprone. Native decisions use the original fake-minus-real margin $\geq0$, with generated images as the positive class. For \tprone, each detector's threshold is selected using only the independent real calibration set and held fixed across all generated sources. The nominal 1\% target describes calibration; the realized test FPR is reported separately. Score directions remain unchanged throughout evaluation.

External collection-level metrics use the sampled records within each collection. XBench means weight its twelve configurations equally, including for AUC; mechanism summaries average the configurations in each group. The three-reference mean gives GenImage, UFD, and Synthbuster equal weight. These are descriptive point estimates. In the tables, blue highlights column maxima among the fourteen complete-coverage configurations at the displayed precision; amber highlights representative gaps discussed in the text. FakeReasoning remains visible but is excluded from these complete-coverage maxima.

\subsection{Preferences Across Generation Paradigms}
\label{sec:mechanism_results}

\begin{figure}[t]
    \centering
    \includegraphics[width=\linewidth]{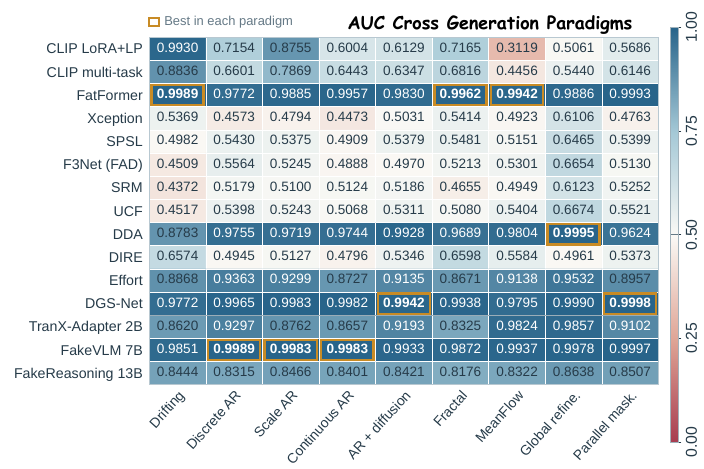}
    \caption{\textbf{Mechanism-level AUC on XBench:} Each column represents a generation-mechanism group, with AUC averaged over its constituent generator configurations. Detector rankings vary across groups, and no single detector achieves the highest AUC in every group. Gold outlines mark column maxima before rounding.}
    \label{fig:5}
\end{figure}

Table~\ref{tab:mechanisms} and Figure~\ref{fig:5} show substantial differences across generation paradigms. DDA detects 26.10\% of Drifting images but 99.10\% of GRN images at the native threshold. TranX-Adapter reaches 96.65\% mean F.Acc on MeanFlow but 62.57\% on FractalMAR. FatFormer has broader XBench coverage: its configuration-level AUC ranges from 97.72\% to 99.95\%, and calibrated recall from 78.50\% to 99.60\%. These results reveal detector-specific coverage within the same evaluation.

For configurations with strong reference discrimination, these gaps can also reflect genuine transfer losses. DDA achieves 98.53\% mean AUC on the three original references, compared with 87.83\% on Drifting, a decrease of 10.70 percentage points. Its Drifting F.Acc and calibrated recall are 26.10\% and 24.40\%, respectively; the latter is 61.27 percentage points below its 85.67\% mean reference recall. TranX-Adapter's reference AUC is 96.19\%, but its FractalMAR-Base AUC is 77.74\%, with 49.20\% F.Acc and 3.80\% calibrated recall. The joint deterioration in discrimination and detection coverage supplies stronger evidence of transfer difficulty than a low TPR alone.

\paragraph{Preferences are detector-specific.}
The difficult configurations differ across detectors (Figure~\ref{fig:4}). DDA recalls 99.30\% of iMF images but 62.10\% of pMF images. TranX-Adapter reverses this ordering, recalling 60.80\% and 93.50\%, respectively. Drifting is challenging for DDA and TranX-Adapter, yet CLIP LoRA + LP achieves 99.30\% AUC and 85.50\% calibrated recall on it. These reversals identify distinct coverage strengths within the same set of generation mechanisms.

\subsection{Preferences Across Evaluation Sources}
\label{sec:source_results}

Table~\ref{tab:sources} shows that detector strengths also depend on evaluation source. DDA maintains AUC above 97\% on all six external collections, compared with 96.85\% on XBench. Its GenAI-Bench and XBench F.Acc values are 95.75\% and 74.89\%; calibrated recalls are 95.31\% and 73.54\% (Table~\ref{tab:recall}), with 1.24\% actual test FPR. DDA leads AUC and calibrated recall on the three added commercial subsets, with larger coverage gaps than aggregate AUC gaps.

FatFormer shows the opposite source preference to DDA. Its mean XBench AUC and calibrated recall are 99.23\% and 93.22\%, compared with 91.39\% and 67.89\% on the three original references. On GenAI-Bench, MNW, and CF, its AUC values are 42.06\%, 73.06\%, and 76.92\%, and its recalls are 1.31\%, 14.40\%, and 16.47\%, respectively. Strong coverage of the tested emerging generation systems thus coexists with substantially weaker coverage of these commercial subsets.

DGS-Net and TranX-Adapter also favor established public collections over some commercial sources. DGS-Net achieves 99.00\%, 99.69\%, and 99.20\% AUC on GenImage, UFD, and XBench, respectively, but only 44.18\% on the GenAI-Bench commercial subset. Its F.Acc there is 0.00\%; on MNW, F.Acc and AUC are 9.15\% and 63.07\%. TranX-Adapter similarly moves from 90.46\% F.Acc and 95.40\% AUC on GenImage to 22.25\% and 72.23\% on GenAI-Bench. These results show that strong performance on established public collections does not establish coverage of recent commercial outputs.

Commercial sources also differ from one another. DGS-Net's F.Acc within CF is 99.20\% on Imagen3 and 97.10\% on Midjourney v6.1, but 0.10\% on each of Firefly Image2 and Image3. DDA retains 99.34\% AUC on the aggregate CF subset. Source-level reporting identifies which commercial generators are covered. Across detectors, these results reveal distinct preferences for particular reference collections and commercial sources.

\subsection{How Detection Coverage Breaks Down}
\label{sec:failure_modes}

\begin{figure}[t]
    \centering
    \includegraphics[width=1\linewidth]{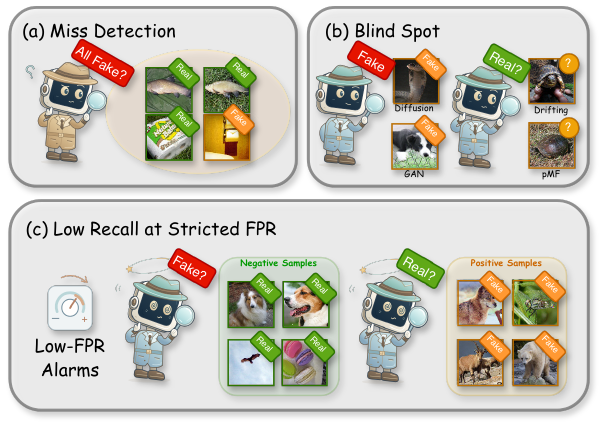}
    \caption{\textbf{Manifestations of detector performance degradation:} (a) False Alarms at the Native Threshold; (b) detection blind spots for specific generation paradigms (low F.Acc); and (c) Low Recall at a Nominal 1\% FPR}
    \label{fig:6}
\end{figure}

The results identify three complementary manifestations of insufficient coverage (in Figure~\ref{fig:6}): weak discrimination, missed detections concentrated on particular generators, and weak recall under a low false-positive budget. They are related, but they answer different questions about a detector's behavior.

\paragraph{Weak discrimination versus transfer loss.}
A detector with weak reference performance provides evidence of limited baseline capability under the evaluated configuration. For example, CLIP multi-task has 39.48\% mean reference AUC and 64.20\% XBench AUC. Its low XBench recall does not establish a loss relative to a strong baseline. FakeReasoning similarly improves from 75.96\% mean reference AUC to 83.64\% on XBench, while retaining only 5.90\% mean calibrated recall under its conditional scoring protocol. In contrast, DDA's and TranX-Adapter's declines from strong reference AUC to particular XBench configurations directly expose transfer losses.

\paragraph{Native accuracy can hide uninformative decisions.}
SRM and DIRE obtain 99.39\% and 99.64\% mean XBench F.Acc, but their R.Acc values are only 0.98\% and 1.12\%. Their XBench AUC values are 50.17\% and 56.74\%. These configurations classify nearly all real inputs as fake, so their high F.Acc does not indicate broad detection capability. Joint reporting of the two class accuracies and AUC reveals this failure immediately.

\paragraph{High AUC can coexist with low-FPR blind spots.}
DGS-Net has 99.20\% mean XBench AUC and 85.47\% mean calibrated recall, yet recalls only 53.50\% of Drifting and 48.90\% of pMF images. Its pMF AUC remains 96.17\%, illustrating that good overall ranking can leave substantial overlap in the real-score tail. Effort detects 93.40\% of MaskGIT images at its native threshold, while its calibrated recall is only 4.20\%. These are operating-point coverage gaps even when aggregate discrimination or native fake accuracy appears strong. The actual test FPR is 0.94\% for DGS-Net and 0.86\% for Effort.

\paragraph{Mechanism averages can hide configuration gaps.}
DDA's MeanFlow F.Acc is 82.00\%, averaging 99.30\% on iMF and 64.70\% on pMF. Within FractalMAR, FakeVLM's F.Acc decreases from 90.60\% on Base to 63.50\% on Large and 58.50\% on Huge; its calibrated recall decreases from 93.60\% to 70.00\% and 65.10\%. DGS-Net shows a smaller FractalMAR recall decrease, from 93.90\% to 90.70\% and 74.70\%. Retaining configuration-level results makes these gaps visible within otherwise strong mechanism summaries.

\paragraph{Complementary strengths across detector families.}
FakeVLM leads mean XBench AUC at 99.34\%, while FatFormer leads mean calibrated recall at 93.22\%. Their other metrics are 88.07\% recall and 99.23\% AUC, respectively; realized test FPRs are 0.84\% and 1.24\%. Source preferences differ: GenAI-Bench recall is 67.69\% for FakeVLM, 1.31\% for FatFormer, and 95.31\% for DDA. TranX-Adapter and FakeReasoning achieve 37.80\% and 5.90\% mean XBench recall, with the latter conditional on valid scores. The leading configuration therefore depends on the metric and source.
\section{Conclusion}
\label{sec:conclusion}
We introduced XBench to evaluate detection across generation mechanisms and sample sources. Its twelve configurations broaden coverage beyond GAN and diffusion settings, while shared real-image controls connect native decisions, discrimination, and low-FPR recall. Across fifteen configurations, the results reveal mechanism and source preferences, and coverage gaps concealed by aggregate scores. FatFormer leads mean XBench recall at the nominal 1\% FPR target, FakeVLM leads mean AUC, and DDA leads recall on the three added commercial subsets. These strengths motivate benchmarks that report detection coverage at the source, mechanism, and configuration levels.
\clearpage
\section*{LLM Usage Statement}
We commit that in our work, LLM participated in the reproduction of the baseline model, result verification, calibration of the experimental code, and text polishing. Furthermore, we ensure that all references to relevant literature are independently searched and verified by humans.

{\small
  \bibliographystyle{ieeenat_fullname}
  \bibliography{main}
}

\clearpage
\appendix
\clearpage
\setcounter{page}{1}
\maketitlesupplementary

\section{Detailed Dataset Composition}
\label{app:data}

\subsection{Evaluation Overview}

Table~\ref{tab:composition} summarizes 54,600 generated records from XBench and six external collections or subsets, alongside the shared real-image sets. A source denotes an XBench configuration or collection-specific generator domain; generators appearing in multiple collections contribute separate domains.

\begin{table}[t]
\centering
\caption{\textbf{Evaluation data composition.} Sources are XBench configurations or collection-specific generator domains. GenAI-Bench, MNW, and CF contain selected commercial subsets. Each real-image set is counted once.}
\label{tab:composition}
\footnotesize
\setlength{\tabcolsep}{4pt}
\renewcommand{\arraystretch}{1.13}
\begin{tabular*}{\linewidth}{@{\extracolsep{\fill}}lrr@{}}
\toprule
Collection / split & Sources & Records \\
\midrule
XBench & 12 & 12,000 \\
GenImage & 8 & 12,000 \\
UniversalFakeDetect & 19 & 12,000 \\
Synthbuster & 9 & 9,000 \\
GenAI-Bench, commercial & 1 & 1,600 \\
MNW, commercial & 8 & 2,000 \\
CF, commercial & 6 & 6,000 \\
\midrule
All generated records & 63 & 54,600 \\
Shared real test & --- & 5,000 \\
Independent real calibration & --- & 5,000 \\
\bottomrule
\end{tabular*}
\end{table}

\subsection{XBench Composition}

\begin{figure}
    \centering
    \includegraphics[width=\linewidth]{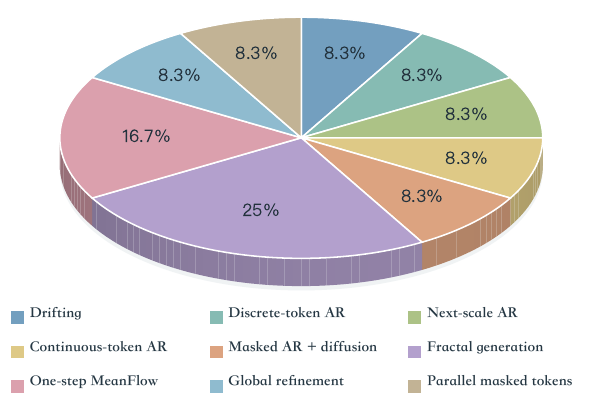}
    \caption{\textbf{Generation-mechanism composition of XBench.} Twelve configurations from ten model families are organized into nine mechanism groups. FractalMAR contributes three configurations, and MeanFlow includes the pixel-space pMF and latent-space iMF implementations.}
    \label{fig:7}
\end{figure}

In Figure~\ref{fig:7}, XBench contains twelve configurations from ten model families, organized into nine generation-mechanism groups. Each configuration contributes 1,000 images, one per ImageNet class, giving consistent class coverage across generators. The collection includes three FractalMAR sizes and two MeanFlow implementations, preserving variation within these mechanism groups. FractalMAR Base, Large, and Huge count as one family, while pixel-space pMF and latent-space iMF count as separate families.

\subsection{External Generated-Image Sources}

Table~\ref{tab:external_source_composition} organizes the 51 external domains into the reporting groups used in the experiments. Commercial generators form a source-based group; the remaining samples are grouped by generation mechanism or their original collection labels. Each domain appears in exactly one group. Publicly distributed collections can include commercial-generator samples, as in GenImage and Synthbuster.

\begin{table}[t]
\centering
\caption{\textbf{External sample composition by reporting group.} Entries count evaluated records; the final row counts generator domains. Groups are mutually exclusive. ``Other'' combines CRN, IMLE, DeepFake, SAN, SITD, and UFD's DALL-E domain.}
\label{tab:external_source_composition}
\footnotesize
\setlength{\tabcolsep}{1.2pt}
\renewcommand{\arraystretch}{1.13}
\begin{tabular*}{\linewidth}{@{\extracolsep{\fill}}lrrrrr@{}}
\toprule
Collection & GAN & Diffusion & Commercial & Other & Total \\
\midrule
GenImage & 1,500 & 9,000 & 1,500 & --- & 12,000 \\
UFD & 4,096 & 4,777 & --- & 3,127 & 12,000 \\
Synthbuster & --- & 5,000 & 4,000 & --- & 9,000 \\
GenAI-Bench & --- & --- & 1,600 & --- & 1,600 \\
MNW & --- & --- & 2,000 & --- & 2,000 \\
CF & --- & --- & 6,000 & --- & 6,000 \\
\midrule
Total records & 5,596 & 18,777 & 15,100 & 3,127 & 42,600 \\
Generator domains & 7 & 18 & 20 & 6 & 51 \\
\bottomrule
\end{tabular*}
\end{table}

\paragraph{GAN samples.}
The GAN group comprises 5,596 records from seven domains: BigGAN in GenImage, and BigGAN, CycleGAN, GauGAN, ProGAN, StarGAN, and StyleGAN in UFD.

\paragraph{Diffusion samples.}
The diffusion group comprises 18,777 records from eighteen domains. GenImage contributes ADM, VQDM, GLIDE, Stable Diffusion v1.4 and v1.5, and Wukong. UFD contributes three GLIDE variants (100-10, 100-27, and 50-27), Guided Diffusion, and three latent-diffusion variants (LDM-100, LDM-200, and LDM-200-CFG). Synthbuster contributes GLIDE, Stable Diffusion v1.3, v1.4, v2, and SDXL.

\paragraph{Commercial samples.}
The commercial group comprises 15,100 records from twenty domains. The original reference collections supply 5,500 records: 1,500 Midjourney images from GenImage and 1,000 images each from DALL-E 2, DALL-E 3, Firefly, and Midjourney v5 in Synthbuster. Three additional subsets contribute 9,600 records from fifteen recent commercial sources:
\begin{itemize}
    \item \textbf{GenAI-Bench:} 1,600 images from Midjourney v6.
    \item \textbf{MNW:} 250 images each from Adobe Firefly v4, Amazon Titan v2, ByteDance Seedream v4, Gemini 2.5 Flash (Nano Banana), Google Imagen4, Midjourney v7, OpenAI GPT-image-1.5, and Recraft v3, totaling 2,000 images.
    \item \textbf{Community Forensics (CF):} 1,000 images each from Firefly Image2, Firefly Image3, Ideogram V1, Ideogram V2, Imagen3, and Midjourney v6.1, totaling 6,000 images.
\end{itemize}
Model names follow the evaluated source labels.

\paragraph{Other source categories.}
The remaining 3,127 records come from UFD's CRN (682), IMLE (682), DeepFake (682), SAN (219), SITD (180), and DALL-E (682) domains. The composition table combines these under ``Other'' for compactness; the experimental source-group results retain all six categories separately, including UFD's original DALL-E label.

\paragraph{Sampling within the original collections.}
GenImage contributes 1,500 records per domain, while Synthbuster contributes all 1,000 official records per domain. UFD contributes 683 records each from BigGAN, GLIDE-50-27, Guided Diffusion, LDM-200-CFG, ProGAN, StarGAN, and StyleGAN; ten further domains contribute 682 each, and SAN and SITD contribute 219 and 180, respectively. These allocations yield 12,000 GenImage, 12,000 UFD, and 9,000 Synthbuster records.

\subsection{Shared Real Images and Record Accounting}

All sources are evaluated against the same 5,000 ImageNet real test images. A separate, non-overlapping set of 5,000 real images calibrates the low-FPR thresholds. Each real-image set is counted once in Table~\ref{tab:composition} and reused across generated sources. The shared test set supplies the real-image control for AUC, R.Acc, and the realized test FPR.

Reported sizes count evaluated source records. Synthbuster's 9,000 records contain 8,995 distinct RGB contents, including five duplicate RGB pairs; CF's 6,000 records contain 5,971 distinct RGB contents. These records remain in the evaluated collections. Some external samples are obtained through third-party mirrors and retain their collection-specific content and processing histories.

\section{The Degradation Matrix of Detectors}
\label{app:degradation_matrix}

This section presents the complete detector--generator results and their changes relative to reference performance. All twelve XBench configurations are retained individually, including the three FractalMAR sizes and the two MeanFlow implementations.

\subsection{Complete Detector--Generator Matrices}

\begin{figure*}[t]
    \centering
    %
    \includegraphics[width=\textwidth]{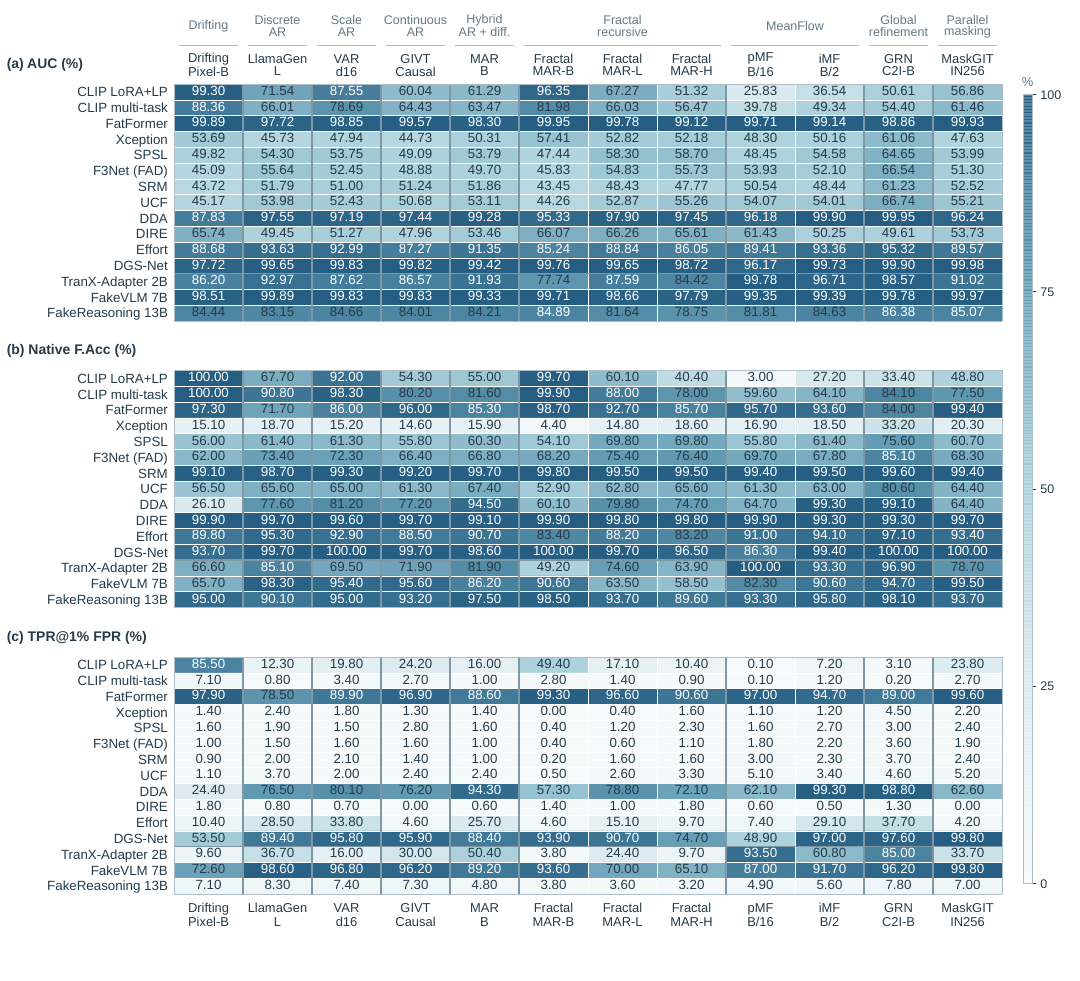}
    \caption{\textbf{Complete detector-generator performance matrices (\%).}
    Each panel contains fifteen detector configurations and twelve XBench
    generation configurations. The panels report (a) AUC, (b) native-threshold
    F.Acc, and (c) TPR at thresholds independently calibrated to a nominal
    1\% FPR. Each metric uses a common color scale across all detector rows.
    FractalMAR sizes and MeanFlow implementations are shown separately.}
    \label{fig:appendix_detection_matrices}
\end{figure*}

Figure~\ref{fig:appendix_detection_matrices} reports AUC, native F.Acc, and TPR@1\% FPR for fifteen detectors and twelve configurations in a shared mechanism order. FractalMAR sizes and MeanFlow implementations remain separate.

\subsection{Changes Relative to Reference Performance}

To relate configuration-level performance to each detector's reference
capability, we compute
\begin{equation}
\begin{aligned}
\overline{M}_d
&= \frac{1}{3}
   \sum_{b\in\mathcal{R}} M_{d,b}, \\
\Delta^M_{d,g}
&= M_{d,g}-\overline{M}_d,
\end{aligned}
\label{eq:appendix_reference_change}
\end{equation}
where $\mathcal{R}$ contains GenImage, UFD, and Synthbuster, and $M$ denotes
AUC or TPR@1\% FPR expressed as a percentage. Each reference collection
receives equal weight. Negative values indicate lower performance than
the detector's reference mean, while positive values indicate higher
performance.

\begin{figure*}[t]
    \centering
    %
    \includegraphics[width=\textwidth]{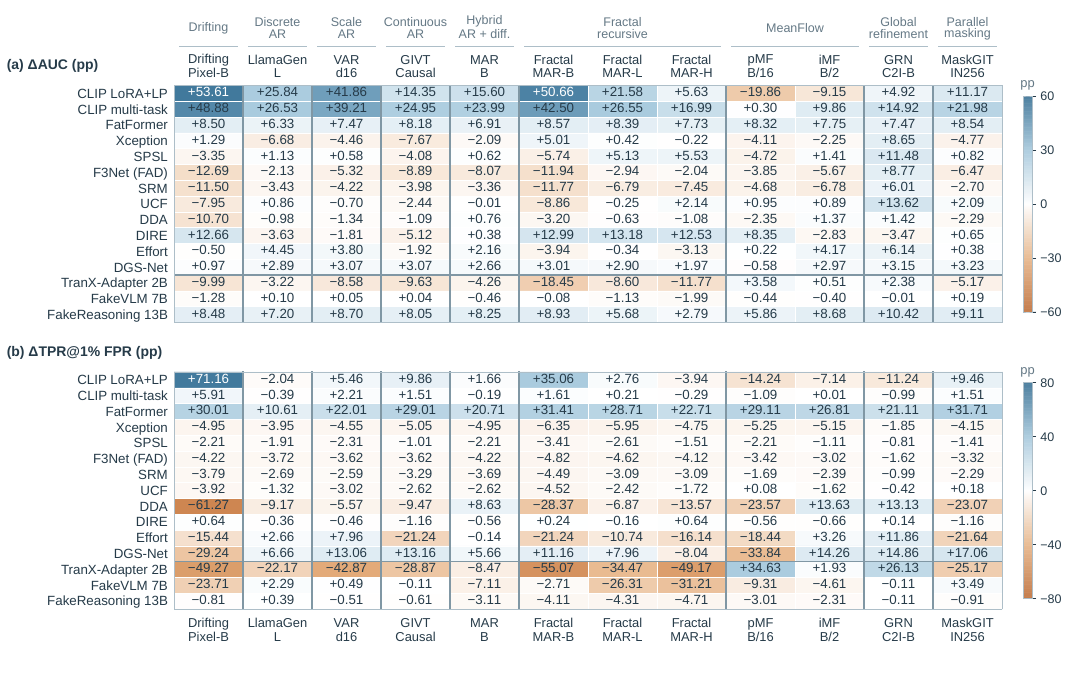}
    \caption{\textbf{Performance changes relative to each detector's
    reference mean.} Entries give the difference, in percentage points,
    between an XBench configuration and the equally weighted mean over
    GenImage, UFD, and Synthbuster. Panels show changes in (a) AUC and
    (b) TPR@1\% FPR. Orange indicates decreases, blue indicates increases,
    and white denotes zero change.}
    \label{fig:appendix_degradation_matrices}
\end{figure*}

Figure~\ref{fig:appendix_degradation_matrices} displays these signed
changes for every detector--generator pair. The absolute matrices and
relative changes provide complementary information: the former show
detection capability on each configuration, while the latter locate
losses and improvements relative to the same detector's reference level.

\subsection{Detector-Wise Minimum Performance}

Table~\ref{tab:appendix_reference_minima} summarizes each detector's
reference mean and minimum performance across the twelve XBench
configurations. AUC and TPR minima are selected independently, so their
associated generators can differ. All tied minima are listed. Reporting
the reference level alongside each minimum distinguishes low absolute
capability from a decrease relative to stronger reference performance.

\begin{table*}[t]
\centering
\caption{\textbf{Reference performance and configuration-level minima.}
Reference values are arithmetic means over GenImage, UFD, and Synthbuster.
Minimum values are taken over the twelve XBench configurations.
AUC and TPR values are percentages; $\Delta$ reports the minimum minus
the reference mean in percentage points. Reference means and differences
use the supplied full-precision metrics, with rounding after aggregation.
Frac.-B/L/H denote FractalMAR Base/Large/Huge.
$\dagger$: conditional results on valid scores.}
\label{tab:appendix_reference_minima}
\footnotesize
\setlength{\tabcolsep}{3pt}
\renewcommand{\arraystretch}{1.13}
\begin{tabular*}{\textwidth}{@{\extracolsep{\fill}}lrrlrrrlr@{}}
\toprule
& \multicolumn{4}{c}{AUC}
& \multicolumn{4}{c}{TPR@1\% FPR} \\
\cmidrule(lr){2-5}
\cmidrule(lr){6-9}
Detector
& Ref. & Minimum & Generator & $\Delta$
& Ref. & Minimum & Generator & $\Delta$ \\
\midrule
CLIP LoRA + LP
& 45.69 & 25.83 & pMF & -19.86
& 14.34 & 0.10 & pMF & -14.24 \\

CLIP multi-task
& 39.48 & 39.78 & pMF & +0.30
& 1.19 & 0.10 & pMF & -1.09 \\

FatFormer
& 91.39 & 97.72 & LlamaGen & +6.33
& 67.89 & 78.50 & LlamaGen & +10.61 \\

Xception
& 52.40 & 44.73 & GIVT & -7.67
& 6.35 & 0.00 & Frac.-B & -6.35 \\

SPSL
& 53.17 & 47.44 & Frac.-B & -5.74
& 3.81 & 0.40 & Frac.-B & -3.41 \\

F3Net (FAD)
& 57.77 & 45.09 & Drifting & -12.69
& 5.22 & 0.40 & Frac.-B & -4.82 \\

SRM
& 55.22 & 43.45 & Frac.-B & -11.77
& 4.69 & 0.20 & Frac.-B & -4.49 \\

UCF
& 53.12 & 44.26 & Frac.-B & -8.86
& 5.02 & 0.50 & Frac.-B & -4.52 \\

DDA
& 98.53 & 87.83 & Drifting & -10.70
& 85.67 & 24.40 & Drifting & -61.27 \\

DIRE
& 53.08 & 47.96 & GIVT & -5.12
& 1.16 & 0.00 & GIVT / MaskGIT & -1.16 \\

Effort
& 89.19 & 85.24 & Frac.-B & -3.94
& 25.84 & 4.20 & MaskGIT & -21.64 \\

DGS-Net
& 96.75 & 96.17 & pMF & -0.58
& 82.74 & 48.90 & pMF & -33.84 \\

TranX-Adapter 2B
& 96.19 & 77.74 & Frac.-B & -18.45
& 58.87 & 3.80 & Frac.-B & -55.07 \\

FakeVLM 7B
& 99.79 & 97.79 & Frac.-H & -1.99
& 96.31 & 65.10 & Frac.-H & -31.21 \\

FakeReasoning 13B$^{\dagger}$
& 75.96 & 78.75 & Frac.-H & +2.79
& 7.91 & 3.20 & Frac.-H & -4.71 \\
\bottomrule
\end{tabular*}
\end{table*}
\section{Checkpoint Sources and Scoring Details}
\label{app:detectors}

This section records checkpoint sources, input processing, and scoring
for fifteen configurations, fixed across all evaluation sources.

FatFormer has 64,600 valid scores across all generated images and real
splits. Its updated results are point estimates without new bootstrap
intervals. FakeReasoning retains 25 scoring failures; real-test coverage
is 4,997/5,000 and calibration coverage is 4,999/5,000. Its metrics use
valid scores without imputation. The other fourteen configurations are
complete.

\subsection{Detector Checkpoint Sources}

Table~\ref{tab:appendix_detector_checkpoints} summarizes the checkpoint
sources and evaluated configurations. These include local training
checkpoints, publicly released weights, and project-supplied copies
of officially released checkpoints. The exact files and implementation
versions are recorded in the experiment manifests.

\begin{table*}[t]
\centering
\caption{\textbf{Detector checkpoint sources and evaluated configurations.}
FF++ denotes FaceForensics++; c23 identifies its compression setting.
The two CLIP variants use local DIRE-residual-trained checkpoints.
FatFormer uses the published ProGAN-trained RGB checkpoint.}
\label{tab:appendix_detector_checkpoints}
\footnotesize
\setlength{\tabcolsep}{4pt}
\renewcommand{\arraystretch}{1.15}
\begin{tabularx}{\textwidth}{
    @{}p{0.18\textwidth}p{0.27\textwidth}X@{}
}
\toprule
Detector & Checkpoint source & Training source / evaluated configuration \\
\midrule

CLIP LoRA + LP
& Local training checkpoint
& CLIP ViT-L/14 with visual LoRA and a binary linear classifier;
trained on DIRE residuals. \\

CLIP multi-task
& Local training checkpoint
& CLIP ViT-L/14 with visual, textual, LoRA, and inversion components;
trained on DIRE residuals. \\

FatFormer
& Official published ProGAN RGB checkpoint
& ViT-L/14; ProGAN RGB training and matching native preprocessing. \\

Xception, SPSL,\newline
F3Net (FAD),\newline
SRM, UCF
& DeepfakeBench v1.0.1 release
& FF++ c23 face-forgery checkpoints.
F3Net uses the FAD branch; UCF retains its dual encoders,
classification heads, and reconstruction components. \\

DDA
& Official Dual Data Alignment release
& DINOv2 ViT-L/14 with LoRA and a single-logit head;
trained using natural RGB images and paired VAE reconstructions. \\

DIRE
& OpenAI ADM release and a locally supplied ImageNet-ADM classifier
& Unconditional $256\times256$ ADM UNet for reconstruction,
followed by a trained ResNet-50 residual classifier. \\

Effort
& Project-supplied copy of the officially released SD1.4 checkpoint
& CLIP ViT-L/14 binary classifier trained on the
GenImage Stable Diffusion v1.4 domain. \\

DGS-Net
& Project-supplied copy of the official second-stage checkpoint
& Complete checkpoint from the two-stage ProGAN four-class
and SD1.4 training setup; predictions use the student branch. \\

TranX-Adapter 2B
& Official Qwen3-VL-2B GenImage checkpoint
& Qwen3-VL-2B with the NPR expert and optimal-transport
fusion module; GenImage fine-tuning configuration. \\

FakeVLM 7B
& Official FakeVLM release
& FakeClue-trained 7B model, using the accompanying
tokenizer and image processor. \\

FakeReasoning 13B
& Official FakeReasoning release with CLIP and DINOv2 weights
& 13B model with CLIP ViT-L/14-336 and DINOv2 ViT-L/14
visual branches, retaining the authors' modified DINO implementation. \\

\bottomrule
\end{tabularx}
\end{table*}

The two CLIP variants receive RGB images during evaluation, providing
a transfer setting for their residual-trained checkpoints. FatFormer
uses the official RGB-trained checkpoint and its matching native
preprocessing across all sources. The five FF++ configurations process full natural images
through their fixed adapters. DIRE retains its reconstruction-residual
pipeline, with the reconstruction UNet and detection classifier
registered as separate components.

Loading checks cover all prediction parameters, including classification
heads and method-specific branches. Effort excludes training-only
regularization states. DGS-Net uses its complete second-stage checkpoint;
TranX-Adapter retains NPR and fusion modules, and FakeReasoning retains
both visual branches.

\subsection{Input Processing}

Table~\ref{tab:appendix_detector_preprocessing} lists input transformations.
XBench images retain native $256\times256$ RGB format before processing;
external images retain released dimensions and use the same fixed adapters.

\begin{table*}[t]
\centering
\caption{\textbf{Detector-specific input processing.}
Crop sizes and resize targets are given in pixels.
ImageNet and CLIP denote their respective channel-normalization
constants. Transformations remain fixed across evaluation sources.}
\label{tab:appendix_detector_preprocessing}
\footnotesize
\setlength{\tabcolsep}{4pt}
\renewcommand{\arraystretch}{1.15}
\begin{tabularx}{\textwidth}{@{}p{0.23\textwidth}X@{}}
\toprule
Detector & Input processing \\
\midrule

CLIP LoRA + LP,\newline CLIP multi-task
& RGB, center crop to $224\times224$, and channel-wise
normalization with mean and standard deviation both equal to $0.5$. \\

FatFormer
& Native RGB preprocessing for the official ProGAN-trained checkpoint. \\

Xception, SPSL, F3Net,\newline SRM, UCF
& RGB, center crop to $256\times256$, and normalization with
mean and standard deviation both equal to $0.5$.
Full images are processed without face detection;
phase, frequency, and residual transformations operate inside
the corresponding models. \\

DDA
& Proportional upscaling to a shorter edge of at least 336 without
padding, center crop to $336\times336$, and CLIP normalization. \\

DIRE
& ADM-based DDIM inversion and reconstruction, followed by
absolute residual extraction, resize to 256,
center crop to $224\times224$, and ImageNet normalization. \\

Effort
& Resize the complete RGB image to $224\times224$ using
OpenCV bilinear interpolation, followed by CLIP normalization. \\

DGS-Net
& Select 24 low-entropy and 25 high-entropy $32\times32$ patches,
rearrange them into a $224\times224$ image,
and apply ImageNet normalization. \\

TranX-Adapter
& The semantic branch uses a centered square crop resized to 256
before checkpoint-processor handling.
The NPR branch uses tiling when needed, a $224\times224$
center crop, and ImageNet normalization. \\

FakeVLM
& Checkpoint CLIP processor: resize the shorter side to 336,
center crop to $336\times336$, and apply CLIP normalization. \\

FakeReasoning
& Pad to a square using the CLIP channel means, then apply
the CLIP 336 processor. The resulting image tensor is shared
by the CLIP and DINO visual branches. \\

\bottomrule
\end{tabularx}
\end{table*}

ImageNet normalization uses mean
$(0.485,0.456,0.406)$ and standard deviation
$(0.229,0.224,0.225)$.
CLIP normalization uses mean
$(0.48145466,0.4578275,0.40821073)$ and standard deviation
$(0.26862954,0.26130258,0.27577711)$.

\paragraph{Reconstruction and patch processing.}
DIRE performs 20 DDIM inversion steps and 20 reconstruction steps
with $\eta=0$. For the input $x$ and reconstruction $\hat{x}$
represented in $[-1,1]$, the residual image is
\begin{equation}
r(x)=\operatorname{uint8}\!\left[
\operatorname{clip}\!\left(
\frac{255}{2}|x-\hat{x}|,0,255
\right)\right].
\end{equation}
Conversion to uint8 truncates fractional values.
The resulting three-channel residual is passed to the detection
classifier. DGS-Net uses a per-image shuffle seed derived from
the decoded RGB content and a fixed seed of 100, making patch
rearrangement repeatable for each image.

\paragraph{Numerical precision.}
The twelve non-MLLM configurations use FP32 classification inference
with TF32 disabled. DIRE uses FP16 UNet convolutions, with diffusion
numerical operations and classification in FP32.
TranX-Adapter and FakeVLM use BF16, while FakeReasoning uses FP16.

\subsection{Continuous Detection Scores}

Larger scores indicate stronger evidence that an image is generated.
For a binary classifier with real and fake logits
$z_{\mathrm{real}}$ and $z_{\mathrm{fake}}$, the detection score is
\begin{equation}
s(x)=z_{\mathrm{fake}}(x)-z_{\mathrm{real}}(x).
\label{eq:appendix_binary_margin}
\end{equation}
This definition applies to the two CLIP variants, FatFormer,
Xception, SPSL, F3Net, SRM, UCF, and Effort.
DDA, DIRE, and DGS-Net use their native single fake logit as $s(x)$.

Native-threshold decisions classify an image as fake when
$s(x)\geq0$, including exact ties. AUC uses the original continuous
scores and their fixed direction. Low-FPR recall uses a
detector-specific threshold calibrated on the independent
real-image set.

\subsection{MLLM Prompts and Scoring}

TranX-Adapter and FakeVLM use fixed candidate-answer likelihoods
adapted for XBench evaluation. For a candidate answer
$a=(a_1,\ldots,a_L)$, image $x$, and prompt $q$, define
\begin{equation}
\begin{aligned}
\ell(a\mid x,q)
&=\sum_{j=1}^{L}
\log p_\theta(a_j\mid x,q,a_{<j}),\\
s(x)
&=\ell(a_{\mathrm{fake}}\mid x,q)
-\ell(a_{\mathrm{real}}\mid x,q).
\end{aligned}
\label{eq:appendix_candidate_margin}
\end{equation}
The complete candidate sequence is scored by teacher forcing.
Token log probabilities are summed without length normalization
or an appended end-of-sequence token.
The prompts below retain the wording used during evaluation.

\paragraph{TranX-Adapter.}
We use the checkpoint's chat template with the generation prompt
enabled and the following question:
\begin{quote}
\small
Determine whether this image is a result of fake or something real.
Just answer ``Real'' or ``Fake''.
\end{quote}
The candidates are \texttt{Real} and \texttt{Fake}.
Scoring uses the custom Qwen3-VL implementation and processor,
including the NPR expert and fusion module.

\paragraph{FakeVLM.}
We retain the official FakeClue question:
\begin{quote}
\small
\texttt{<image>}Does the image looks real/fake?
\end{quote}
The candidate sequences are
\verb| This image is real.| and
\verb| This image is fake.|.
Each begins with one space and includes the final period.
The tokenizer retains the beginning-of-sequence token,
with automatic end-of-sequence insertion disabled.
The question is supplied directly, without an additional chat wrapper.

\paragraph{FakeReasoning.}
We use the official \texttt{llava\_v1} template.
The image token is followed by a newline and the question:
\begin{quote}
\small
Is this image real or fake? Please describe the image,
reasoning step-by-step and conclude with
`this image is real' or `this image is fake'.
\end{quote}
Inference uses greedy decoding with at most 512 new tokens.
The adapter locates the class word in the first
\texttt{<CONCLUSION> This image is real/fake} conclusion.
At the corresponding generation step $t$, the score is
\begin{equation}
s(x)=z_t(\mathrm{fake})-z_t(\mathrm{real}).
\label{eq:appendix_reasoning_margin}
\end{equation}
The class words must align with the single tokens
\texttt{real} (ID 1855) and \texttt{fake} (ID 25713).
The preceding generated reasoning forms part of the conditioning
context for this score.

Ranking and threshold metrics use continuous scores. TranX-Adapter
and FakeVLM score fixed candidates; FakeReasoning scores conclusions
conditioned on generated reasoning. Free-text verdicts are recorded
separately.

\subsection{Threshold Calibration and Score Coverage}

Each detector uses a source-invariant threshold from valid real calibration
scores. For $N$ descending scores, the threshold is the next representable
value above the $(\lfloor0.01N\rfloor+1)$-th largest score. This excludes
boundary ties and limits calibration false positives to
$\lfloor0.01N\rfloor$. Test TPR and realized FPR use the corresponding
test scores.

\end{document}